%% file: main.tex
\documentclass[letterpaper]{paperstyle}
\usepackage{tabularx}
\usepackage{microtype}
\usepackage{iftex}
\ifXeTeX
\fi
\graphicspath{{figures/}}
\input{metadata}
\input{sections/00_abstract}

\begin{document}
\maketitle
\input{sections/00_teaser}
\input{sections/01_introduction}
\input{sections/02_related_work}
\input{sections/03_method}
\input{sections/04_experiments}

\input{sections/05_conclusion}
\bibliographystyle{unsrtnat}
\begingroup
\setlength{\bibsep}{0pt plus 1pt}
\renewcommand{\bibfont}{\small\raggedright}
\bibliography{references}
\endgroup
\startappendix
\input{sections/supplement}

\end{document}

%% file: metadata.tex
\renewcommand{\papertitleplain}{STIER: Stereo-Anchored, Identity-Aware Metric 4D Hand Egocentric Reconstruction for Robot Learning}
\title{\papertitleplain}
\author{%
  Yuanfan Xu\textsuperscript{1,*}, \enspace Zhehao Xu\textsuperscript{1,*}, \enspace
  Shurui Zheng\textsuperscript{1,2}, \enspace Chendianer Feng\textsuperscript{1,3},\\
  Jiesen Zhao\textsuperscript{1,4}, \enspace Kunyang Lin\textsuperscript{1}, \enspace
  Feng Gao\textsuperscript{1}, \enspace Chao Yu\textsuperscript{2,\textdagger}}
\affiliations{%
  \textsuperscript{1}Striding AI\quad
  \textsuperscript{2}Tsinghua University\\
  \textsuperscript{3}University of Science and Technology Beijing\quad
  \textsuperscript{4}Beihang University}
\authornotes{\textsuperscript{*}Equal contribution.\quad
  \textsuperscript{\textdagger}Corresponding author.}
\headerlogo{\includegraphics[width=29mm,trim=449.1bp 75.8bp 0bp 99.2bp,clip]{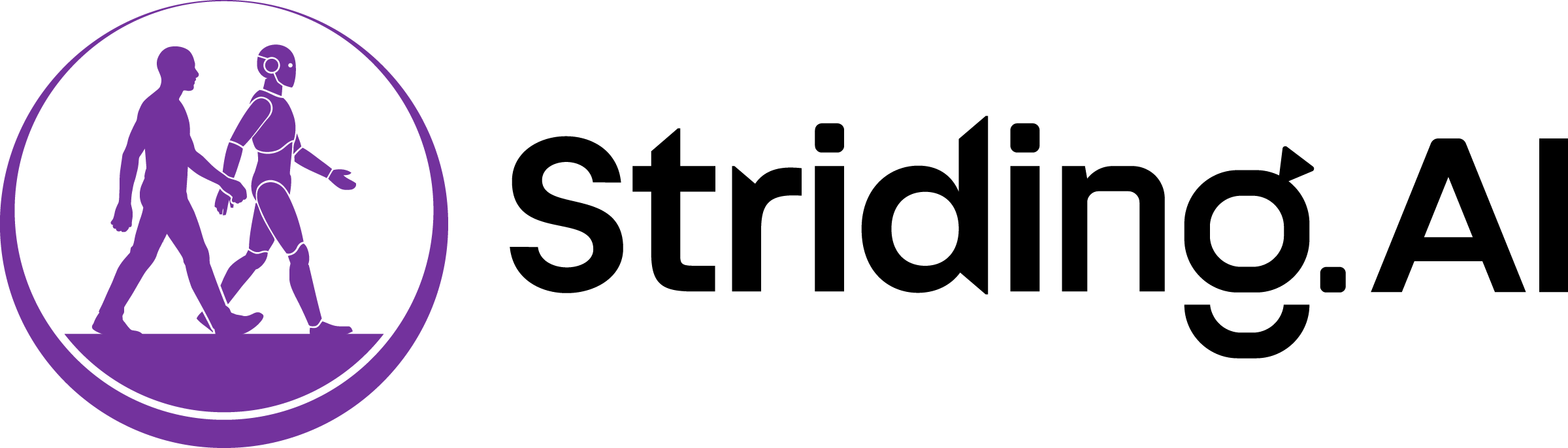}}
\projecturl{https://stier-ego.github.io/}
\paperdate{December 4, 2026}
\renewcommand{\paperauthorsplain}{Yuanfan Xu, Zhehao Xu, Shurui Zheng, Chendianer Feng, Jiesen Zhao, Kunyang Lin, Feng Gao, Chao Yu}
\renewcommand{\paperkeywords}{egocentric vision, 4D hand reconstruction, stereo vision, robot learning}

%% file: sections/00_abstract.tex
\abstracttext{
Scaling robot learning requires diverse demonstrations with reliable action supervision, yet teleoperation remains costly. Egocentric videos offer a scalable source of experience, but their use requires accurate hand-motion annotations. Monocular recovery is ambiguous in absolute hand scale and depth, which are important for spatially grounded robot manipulation. Calibrated stereo views provide geometric constraints. A unified framework must also maintain wearer-hand association across views and time while supporting different devices. We present STIER, an offline pipeline that uses a fine-tuned vision-language model to select the wearer's hands, tracks them over time, and anchors temporal hand reconstructions to stereo estimates of scale and position. Experiments on HOT3D, UmeTrack, and SHOW3D demonstrate a 43.8\% average reduction in absolute MPJPE over the best baseline per dataset. Across three real-robot tasks, policies trained with STIER-reconstructed motion achieve 2.7 times the average success rate of the two monocular baselines.
}

%% file: sections/00_teaser.tex
\begin{figure}[!htbp]
\centering
\includegraphics[width=\textwidth]{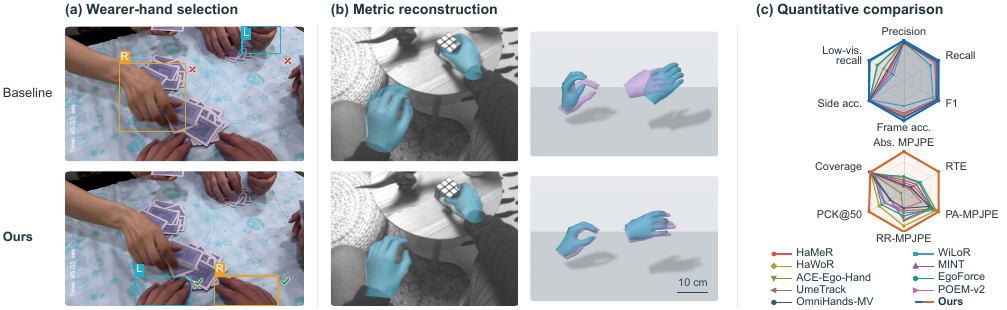}
\caption{\textbf{STIER} reconstructs identity-consistent metric hand motion from stereo egocentric videos. Comparisons with WiLoR~\cite{wilor} (Baseline) illustrate wearer-hand selection among other people (a) and improved metric placement in a shared 3D view (b). Cyan/purple meshes denote predictions/references. (c) HOT3D identification (top) and three-dataset mean reconstruction (bottom), normalized per metric (best $=1$; higher is better).}
\label{fig:teaser}
\end{figure}

%% file: sections/01_introduction.tex
\section{Introduction}
\label{sec:intro}
A major obstacle to general-purpose robot learning is the limited availability of diverse demonstrations with reliable action supervision. Large language and vision-language models benefit from internet-scale text and images, whereas robot policies require data grounded in physical interaction. Teleoperation provides such data, but extending collection across tasks and environments requires robot hardware, operator effort, and repeated deployment~\cite{egomimic,aceego0}. Scaling robot learning calls for diverse, low-cost demonstrations.

Egocentric human demonstrations offer a scalable source of this experience. Wearable cameras record hands, objects, and their interactions during everyday activity, allowing collection across people and environments without deploying a robot at each site. These data are now widely used to pretrain robot foundation \mbox{models}~\cite{egoscale,joyai,lda1b,tau0wm,motus,dyna2,natura1}. They also support task-specific policy learning and post-training~\cite{egomimic,humanego,egoscale}. Such demonstrations are collected with wearable cameras that differ in their visual coverage and geometric constraints.

\begingroup
\clubpenalty=10000
Current capture systems range from lightweight monocular cameras to stereo and multi-camera devices. \mbox{Monocular} setups, exemplified by the head-mounted cameras in \mbox{EPIC-KITCHENS-100}~\cite{epickitchens100}, make everyday recording practical. Multi-camera setups extend visual coverage, and \mbox{calibration} between overlapping views provides geometric constraints for metric reconstruction. These advantages are making multi-camera configurations an increasingly common choice for robot-learning data collection, from headsets and smart glasses in HOT3D~\cite{hot3d} to dedicated rigs in EgoLive and EgoVerse~\cite{egolive,egoverse}.\par
\endgroup

Using these recordings as action supervision requires structured motion annotations, such as head-camera poses, hand joints, and wrist trajectories. Coordinate alignment and action mapping make them compatible with robot demonstrations at the training interface~\cite{egoverse,egoscale,aceego0}. Accurate motion recovery thus connects scalable video collection to usable training data.

Existing methods provide several building blocks for this recovery. Image-based models estimate hand pose and shape~\cite{wilor}, temporal models recover motion across frames~\cite{hawor,mint}, and multi-view trackers exploit complementary observations~\cite{umetrack}. Offline pipelines further combine these capabilities with geometric refinement~\cite{joyai,megovista,esther}. Using these components for metric annotation poses three challenges: recovering absolute hand position, maintaining target-hand identity, and adapting to different capture setups.

First, plausible monocular reconstructions can still misestimate metric hand size and position~\cite{wilor,hawor,mint}. WiLoR and other monocular trackers in HumanEgo exhibit systematic depth offsets of 5--11\,cm~\cite{humanego}, whereas stereo hand tracking from Aria's Machine Perception Services (Aria-MPS) achieves a mean 3D keypoint error of 2.28\,cm on the HOT3D-Aria benchmark~\cite{ariampsbenchmark}. In HumanEgo's Serve Bread task, replacing WiLoR with Aria-MPS raises real-robot success from 45\% to 95\%, illustrating the benefit for policy learning.

Second, reliable stereo reconstruction requires matching the same physical hand across views. This becomes difficult when parallax and occlusion leave detections incomplete or side predictions inconsistent. Mismatches may then combine different hands, including the wearer's and a bystander's~\cite{megovista}, corrupting triangulated positions and scale estimates. Occlusion also complicates temporal association, as tracking may resume on the wrong hand after reappearance~\cite{hawor}. Geometric fusion therefore requires consistent observations of the same wearer hand.

Third, datasets such as EgoVerse pool recordings from institutions and suppliers with different camera models and layouts~\cite{egoverse}. MEgoVista, for example, is developed and evaluated around three calibrated fisheye views from its dedicated MEgo View headset~\cite{megovista}. Reusing pretrained hand estimators across devices requires accounting for each device's projection model and calibration.

With consistent wearer-hand association, calibrated stereo observations can anchor the scale and position of temporal hand reconstructions while preserving their \mbox{articulated structure}. We therefore propose STIER, an offline framework that integrates semantic hand association and stereo-anchored reconstruction using each device's calibration (Fig.~\ref{fig:teaser}).
Our contributions:
\begin{enumerate}
    \item We introduce a semantic hand association framework with a vision-language model fine-tuned to jointly select the wearer's left and right hands. Per-view selection and temporal tracking establish the observations used for cross-view association and metric reconstruction.
    \item We develop a calibration-aware pipeline for metric 4D hand reconstruction across capture configurations. It preserves the articulated structure of temporal hand estimates while anchoring their scale and position to accepted stereo observations.
    \item STIER can benefit robot learning. It reduces absolute MPJPE by over 40\% on average relative to the strongest baselines (Table~\ref{tab:main}). Policies trained with the reconstructed motion achieve a mean success rate of 60.0\% across three real-robot tasks, compared with an average of 22.5\% for policies trained on motion from the two monocular baselines.
\end{enumerate}

%% file: sections/02_related_work.tex
\section{Related Work}
\label{sec:related}
\subsection{Egocentric Data Collection}
Egocentric collections support different learning objectives. Some approaches learn transferable visual representations from human videos~\cite{r3m}, whereas others use explicit motion supervision, including wrist trajectories and hand articulation~\cite{egoscale,egomimic}. These goals require different observations and motion annotations.

Lightweight monocular cameras make everyday recording practical, as exemplified by the head-mounted GoPros in EPIC-KITCHENS-100~\cite{epickitchens100}. Broader efforts such as Ego4D extend this visual record across environments and devices~\cite{ego4d}. Capturing motion alongside appearance also draws on the integrated sensing of headsets and smart glasses: EgoDex uses Apple Vision Pro's native hand and body tracking~\cite{egodex}, and HOT3D provides synchronized, calibrated views from Project Aria and Quest~3~\cite{hot3d}. Dedicated rigs extend multi-camera capture to large-scale field collection, including EgoLive's stereo JoyEgoCam~\cite{egolive} and the custom stereo-fisheye rigs in EgoVerse's industrial collection~\cite{egoverse}. Reconstruction must therefore account for each device's camera model and calibration.

\subsection{Egocentric Data Processing}
\noindent\textbf{Hand reconstruction.}\enspace
Learned hand priors allow HaMeR and WiLoR to recover detailed pose and shape from individual images~\cite{hamer,wilor}. Additional spatial context helps constrain absolute position, as in EgoForce's use of the forearm~\cite{egoforce}. Recovering motion from video further requires accounting for camera movement and gaps in hand \mbox{visibility}. HaWoR combines camera-frame hand motion with an estimated camera trajectory to obtain world-space motion~\cite{hawor}, whereas MINT jointly predicts hand and camera motion~\cite{mint}. Temporal priors also support recovery through occlusion and out-of-view intervals, as explored by ACE-Ego-Hand using video-diffusion features~\cite{acehand}. Cross-view agreement provides another way to constrain 3D reconstruction. Methods such as the UmeTrack tracker and POEM fuse observations at inference~\cite{umetrack,poem,poemv2,omnihands,esther}. Cross-view consistency trains single-view estimators in HaMuCo~\cite{hamuco} and enables dual-view adaptation in S2DHand~\cite{s2dhand}.

\smallskip
\noindent\textbf{Structured motion annotation pipelines.}\enspace
For dataset annotation, reconstruction models are combined with geometric and temporal refinement. EgoPipeline generates world-space supervision from monocular video~\cite{mint}. Calibrated views provide additional constraints for model fitting: JoyAI-RA refines HaMeR estimates through stereo reprojection and temporal optimization~\cite{joyai}, and MEgoVista combines wearer-aware detection with multi-view metric depth and full-sequence fitting~\cite{megovista}. ESTHER uses calibrated teacher fitting to train a stereo-temporal predictor~\cite{esther}; SHOW3D obtains annotations through ego-exo triangulation and personalized hand-model fitting~\cite{show3d}. STIER instead estimates scale and position from stereo while retaining the articulated structure of pretrained temporal models.

%% file: sections/03_method.tex
\section{Method}
\label{sec:method}

\subsection{Overview}
\label{sec:task}
\begin{figure}[!t]
    \centering
    \includegraphics[width=\linewidth]{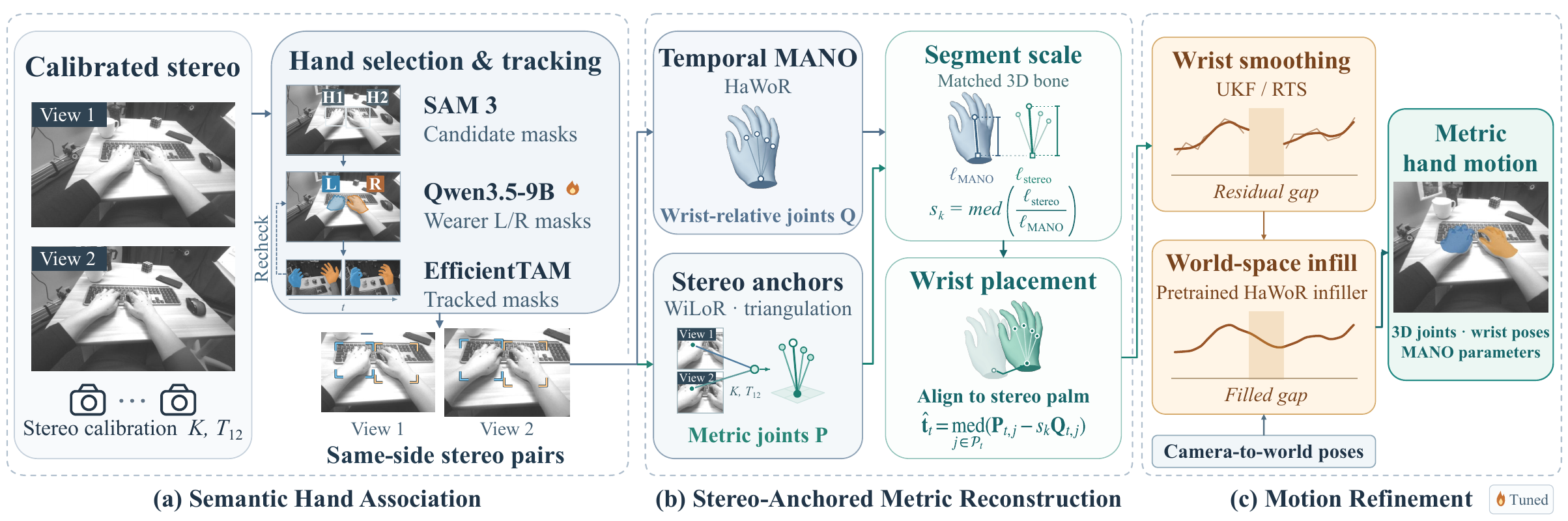}
    \captionsetup{skip=7pt}
    \caption{\textbf{STIER overview.} (a) Qwen~\cite{qwen35model} selects SAM~3~\cite{sam3} masks for EfficientTAM~\cite{efficienttam} tracking. (b) Stereo joints $\mathbf P$ anchor MANO~\cite{mano} joints $\mathbf Q$. (c) Refinement yields metric 3D joints, wrist poses, and MANO parameters.}
    \label{fig:system}
\end{figure}

\begingroup
\clubpenalties 2 10000 0
Given synchronized stereo videos with known calibration, STIER reconstructs the wearer's metric hand motion as 3D joints, wrist poses, and MANO parameters~\cite{mano} (Fig.~\ref{fig:system}). We first select the wearer's left and right hands in each view with a task-fine-tuned Qwen model~\cite{qwen35model}, then track them over time and pair observations of the same hand across views. For each associated hand, HaWoR supplies temporal MANO structure, while WiLoR provides image-space joints for calibrated stereo triangulation. The accepted stereo observations anchor the scale and position of the model-based reconstruction while preserving its articulated structure. We then smooth wrist translation and use time-synchronized metric camera poses to express the motion in world coordinates for gap completion.\par
\endgroup

\subsection{Semantic Hand Association}
\label{sec:identity}
Anatomical side alone cannot identify the wearer's hands, and occlusion can fragment their tracks. We therefore combine semantic selection with temporal tracking. SAM~3~\cite{sam3} generates candidate masks. For each view independently, a task-fine-tuned Qwen3.5-9B selector receives the full image with candidate IDs and expanded wrist and forearm crops. It jointly selects candidates for the wearer's left and right hands, allowing either side to remain unassigned.

The selected masks initialize EfficientTAM~\cite{efficienttam} for temporal propagation. Periodic reassessment and changes in candidate continuity trigger renewed selection. For short gaps with consistent identity support, interpolated hand regions supply reconstruction crops. At synchronized frames, we pair each selected wearer hand with its same-side observation in the other view, then apply geometric checks.

We fine-tune Qwen3.5-9B exclusively on our own recordings and EgoSuite100K data~\cite{lightwheel2026egosuite} for joint selection of the wearer's left and right hands. GPT-6 Astra supplies wearer-ownership and anatomical-side annotations, which we manually screen to remove incorrect labels and low-quality examples.

\begingroup
\widowpenalties 2 10000 0
For subsequent temporal reconstruction, we group frame indices into segments $\mathcal S_k$, indexed by $k$, each corresponding to one wearer hand within a continuous camera trajectory.\par
\endgroup

\subsection{Stereo-Anchored Metric Reconstruction}
\label{sec:geometry}
\label{sec:fusion}
For each associated hand, we combine temporal MANO structure with calibrated stereo geometry in the primary-camera (camera~1) frame, omitting the hand \mbox{identity index}. We first adapt the model inputs to the source camera geometry, then estimate a shared hand shape and use accepted stereo observations to determine segment scale and \mbox{framewise wrist position}.

\noindent\textbf{Perspective model inputs.}\enspace
To reuse HaWoR across camera models, we construct its primary-view input through a hand-centered virtual camera, following perspective-crop geometry~\cite{pcl}. The source intrinsic and distortion calibration, denoted $K$ in Figure~\ref{fig:system}, defines the projection $\pi_1$ from camera coordinates to source pixels. For each temporal window, rays through hand regions determine a fixed virtual-to-primary rotation $R_{1v}\in\mathbb R^{3\times3}$ and virtual pinhole intrinsics $K_v\in\mathbb R^{3\times3}$ covering the dilated regions. The virtual and primary cameras share an optical center, yielding the following mappings for a homogeneous virtual pixel $\bar{\mathbf u}^{v}=(u,v,1)^\top$ and predicted 3D point:
\begin{equation}
    \mathbf u^1=\pi_1\!\left(R_{1v}K_v^{-1}\bar{\mathbf u}^{v}\right),
    \qquad \mathbf X^1=R_{1v}\mathbf X^{v}.
    \label{eq:virtual}
\end{equation}
Here $\mathbf u^1\in\mathbb R^2$ is the source pixel, and $\mathbf X^v,\mathbf X^1\in\mathbb R^3$ represent the same predicted point in the virtual and primary frames. After undoing the model's left-hand mirroring, we rotate its root orientation and translation into the primary frame. Image rotations and resizing are accounted for when mapping predictions back to source pixels, and invalid projection support is excluded. We use the same pretrained hand-reconstruction weights across datasets.

\noindent\textbf{Temporal MANO structure.}\enspace
Using these perspective inputs, HaWoR~\cite{hawor} estimates hand pose and shape in overlapping temporal windows. We return each estimate to the primary-camera frame before blending overlaps. To maintain a consistent hand structure within each segment $\mathcal S_k$, we share one shape while allowing articulation and global motion to vary. Let $t$ index frames and $\mathcal D_k\subseteq\mathcal S_k$ contain the frame indices of valid HaWoR estimates before motion completion (direct estimates), with shape $\boldsymbol\beta_t$, local pose $\boldsymbol\theta_t$, and primary-camera root rotation $R_t$. Let $F_j$ return MANO joint $j$'s position for $j=0,\ldots,20$, with $j=0$ at the wrist. We use the componentwise median shape and recompute wrist-centered joints:
\begin{equation}
\begin{gathered}
\bar{\boldsymbol\beta}_k
    =\operatorname{med}_{t\in\mathcal D_k}\boldsymbol\beta_t,\\
 \mathbf Q_{t,j}
    =F_j(R_t,\boldsymbol\theta_t,\bar{\boldsymbol\beta}_k)
      -F_0(R_t,\boldsymbol\theta_t,\bar{\boldsymbol\beta}_k).
\end{gathered}
\label{eq:shape}
\end{equation}
Here $\mathbf Q_{t,j}\in\mathbb R^3$ is the wrist-relative joint position in primary-camera axes, with $R_t$ already applied.

\noindent\textbf{Stereo scale and localization.}\enspace
To anchor this wrist-relative structure metrically, WiLoR~\cite{wilor} predicts corresponding joints in the associated hand regions. We map these predictions back to source pixels $\mathbf u_{t,j}^c\in\mathbb R^2$ for cameras $c\in\{1,2\}$, then use the source inverse projection $\rho_c$ to obtain unit rays in camera~$c$. We express the rays in the primary frame using the calibrated transform $T_{1c}:\mathbf X^c\mapsto R_{1c}\mathbf X^c+\mathbf o_c$. Here $R_{1c}$ rotates camera-$c$ axes into this frame, and $\mathbf o_c\in\mathbb R^3$ is the camera center in meters. Figure~\ref{fig:system} denotes the fixed transform from camera~2 to camera~1 by $T_{12}$. With unit ray directions $\mathbf d_{t,j}^{c}=R_{1c}\rho_c(\mathbf u_{t,j}^{c})$ and distances $\lambda_c$ along the rays, we find the closest points on the two viewing lines and take their midpoint:
\begin{equation}
\begin{gathered}
(\lambda_1^*,\lambda_2^*)=\arg\min_{\lambda_1,\lambda_2}
 \left\|\mathbf o_1+\lambda_1\mathbf d_{t,j}^1
       -\mathbf o_2-\lambda_2\mathbf d_{t,j}^2\right\|_2^2,\\
 \mathbf P_{t,j}=\tfrac12\sum_{c=1}^{2}
       \left(\mathbf o_c+\lambda_c^*\mathbf d_{t,j}^{c}\right).
\end{gathered}
\label{eq:triangulation}
\end{equation}
Here $\mathbf P_{t,j}\in\mathbb R^3$ is the triangulated joint position in the primary-camera frame, expressed in meters. Joint acceptance requires $\lambda_c^*>0$ and checks on range, ray separation, triangulation angle, and reprojection error. A retained stereo hand observation must include the wrist and at least three of the five finger-base landmarks; we denote its accepted palm-joint indices by $\mathcal P_t$.

The accepted stereo joints establish one scale per segment. Let $\mathcal E_k$ contain frame--bone pairs $(t,(a,b))$ from the 20 model bones, with endpoint indices $a,b$. Each pair requires a valid direct estimate and two retained stereo endpoints with matching hand identity. We estimate the \mbox{segment scale} $s_k>0$ as
\begin{equation}
 s_k=\operatorname{med}_{(t,(a,b))\in\mathcal E_k}
 \frac{\|\mathbf P_{t,b}-\mathbf P_{t,a}\|_2}
      {\|\mathbf Q_{t,b}-\mathbf Q_{t,a}\|_2}.
 \label{eq:scale}
\end{equation}
The numerator and denominator correspond to $\ell_{\mathrm{stereo}}$ and $\ell_{\mathrm{MANO}}$ in Figure~\ref{fig:system}. Pooling these bone-length ratios over the segment reduces dependence on individual observations and allows valid bones to contribute despite missing joints.

Given an accepted segment scale, the same stereo observations place the model in each frame. For a valid direct estimate, we estimate metric wrist translation $\hat{\mathbf t}_t\in\mathbb R^3$ by aligning its scaled palm joints with the accepted stereo landmarks using the componentwise median
\begin{equation}
 \hat{\mathbf t}_t=\operatorname{med}_{j\in\mathcal P_t}
       (\mathbf P_{t,j}-s_k\mathbf Q_{t,j}).
 \label{eq:palm}
\end{equation}
This translation positions all 21 model joints, including those without a stereo estimate. When stereo support for the palm is insufficient, we estimate metric wrist depth using an affine mapping fitted to paired model and stereo wrist depths from the same segment. This depth places the wrist on its ray in the primary camera.

When the primary view lacks a valid HaWoR estimate, we use an available estimate of the same hand from the secondary view and transform it into the primary-camera frame. Surrounding endpoints or a depth mapping fitted in the secondary view constrain its metric placement.

\subsection{Motion Refinement}
\label{sec:refinement}
\noindent\textbf{Translation smoothing.}\enspace
The preceding stage yields metric hand positions frame by frame. To obtain temporally consistent motion, we smooth wrist translation with an unscented Kalman filter (UKF)~\cite{ukf} and a Rauch--Tung--Striebel (RTS) smoother~\cite{rts}, adapting the implementation in MINT's EgoPipeline~\cite{mint}. Observation uncertainty reflects the stereo geometry or depth-fit residuals used for each position estimate. The refined translation $\tilde{\mathbf t}_t$ gives metric joint positions $\widehat{\mathbf J}_{t,j}^{1}\in\mathbb R^3$ in the primary frame:
\begin{equation}
 \widehat{\mathbf J}_{t,j}^{1}=s_k\mathbf Q_{t,j}+\tilde{\mathbf t}_t.
 \label{eq:output}
\end{equation}
To fill the gaps remaining after smoothing, we use metric camera poses synchronized with the video to transform the reconstructed wrist positions and root orientations into world coordinates. HaWoR's pretrained infiller~\cite{hawor} uses this motion as context, with each window restricted to the same hand within a continuous camera trajectory. Endpoint corrections align the completed wrist translations and joint rotations with the surrounding metric reconstructions. We map the completed motion to the \mbox{primary-camera frame}.

%% file: sections/04_experiments.tex
\section{Experiments}
\label{sec:experiments}

Our experiments evaluate metric hand reconstruction across capture configurations and its utility for robot learning. We first compare reconstruction performance across three benchmarks, then examine how semantic target selection affects hand identification and downstream 3D accuracy. We then test whether the resulting motion annotations improve real-robot policy learning. Finally, ablations assess the contributions of stereo geometry, articulated hand structure, and backend refinement.

\subsection{Experimental Setup}
\label{sec:eval-protocol}
\noindent\textbf{Datasets.}\enspace
Our evaluation comprises 240 HOT3D-Quest~\cite{hot3d} clips from 48 recordings, 198 UmeTrack~\cite{umetrack} recordings, and 64 SHOW3D~\cite{show3d} recordings. The first two datasets provide motion-capture-supported references. SHOW3D provides algorithm-generated hand-v2 references for in-the-wild data. We evaluate a single fine-tuned Qwen checkpoint zero-shot on all three benchmarks. We compare complete systems using public baseline checkpoints and their respective input interfaces. To control for the choice of camera-pose estimator, we use the same SLAM pipeline as the HaWoR baseline for motion completion across all three benchmarks. We score 20 common joints in the designated reference-camera frame.

\input{tables/main_results}

\noindent\textbf{Evaluation Metrics.}\enspace
We report mean per-joint position error (MPJPE) without alignment (Abs.) and after Procrustes alignment (PA-MPJPE; PA). Root translation error (RTE) measures the Euclidean distance between predicted and reference wrists. Jitter measures the mean magnitude of joint-position second differences over consecutive valid 30\,Hz frame triples (mm/frame$^2$). Percentage of correct keypoints within 50\,mm (PCK@50) measures metric joint accuracy. Detection recall measures hand localization with correct anatomical side, whereas complete-hand coverage (Cov.) measures complete joint output. Errors use valid prediction--reference pairs, whereas PCK@50 and coverage count missing outputs as failures. Scores are averaged equally over recordings. The appendix details the evaluation and matching protocols.

\subsection{Metric Reconstruction}

STIER achieves the lowest absolute MPJPE on all three benchmarks (Table~\ref{tab:main}), outperforming image-based regressors, temporal reconstruction models, and stereo trackers. The largest gains occur on HOT3D and SHOW3D, where it reduces error by 67.0\% and 53.7\% relative to the strongest baseline on each dataset. It also achieves the lowest RTE and highest PCK@50 on both datasets. The improvements therefore extend beyond wrist localization to the proportion of reference joints reconstructed within 50\,mm.

\begin{figure}[!t]
    \centering
    \includegraphics[width=0.80\linewidth]{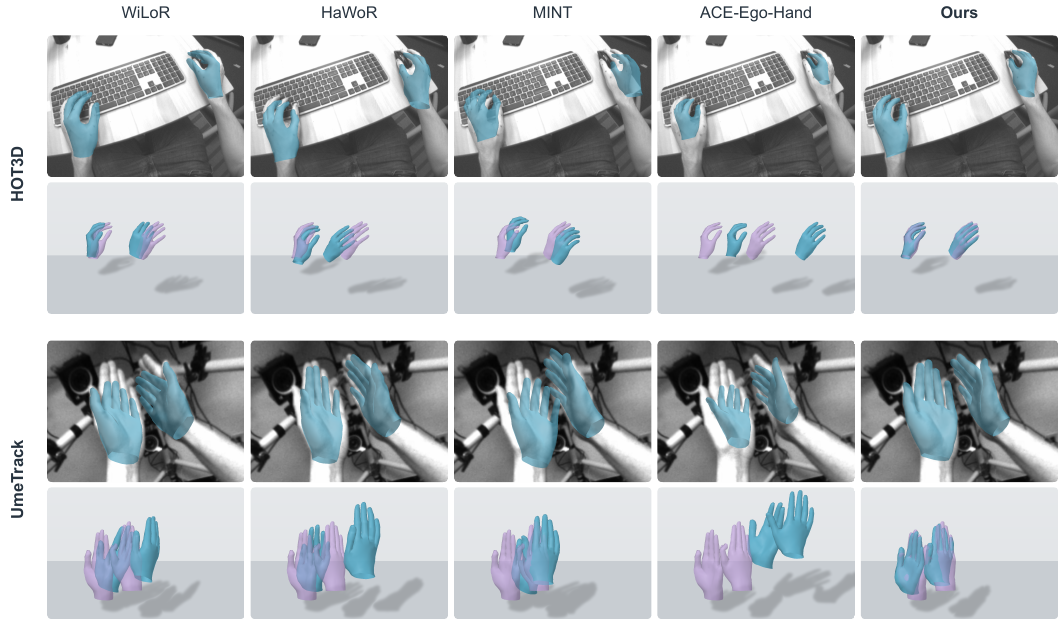}
    \caption{\textbf{Bimanual metric placement on HOT3D~\cite{hot3d} and UmeTrack~\cite{umetrack}.} Shared virtual views preserve the scale and relative placement of predictions (cyan) and references (lilac).}
    \label{fig:bimanual-reconstruction}
\end{figure}

In zero-shot transfer to UmeTrack, STIER reduces absolute MPJPE by 39.4\% relative to HaWoR, the strongest baseline other than the native tracker. It also improves on the native tracker by 10.8\%, although the latter retains lower RTE and higher PCK@50.

Figure~\ref{fig:bimanual-reconstruction} illustrates why image-space agreement is insufficient for this task. Baseline meshes can align plausibly with visible hands yet differ from the references in scale and relative bimanual placement. The shared virtual views expose these discrepancies by preserving hand size and the distance between the two hands. STIER more closely matches the references in both examples, complementing the quantitative evaluation with a direct comparison of bimanual spatial arrangement.

\subsection{Target-Hand Association}

We evaluate target-hand association on a 48-clip subset of the HOT3D evaluation set (Table~\ref{tab:identity}) to test whether semantic selection improves hand identification and the resulting 3D reconstruction. Identification requires spatial matching to the reference hand and correct anatomical side.

\begin{figure}[!t]
    \centering
    \includegraphics[width=0.92\linewidth]{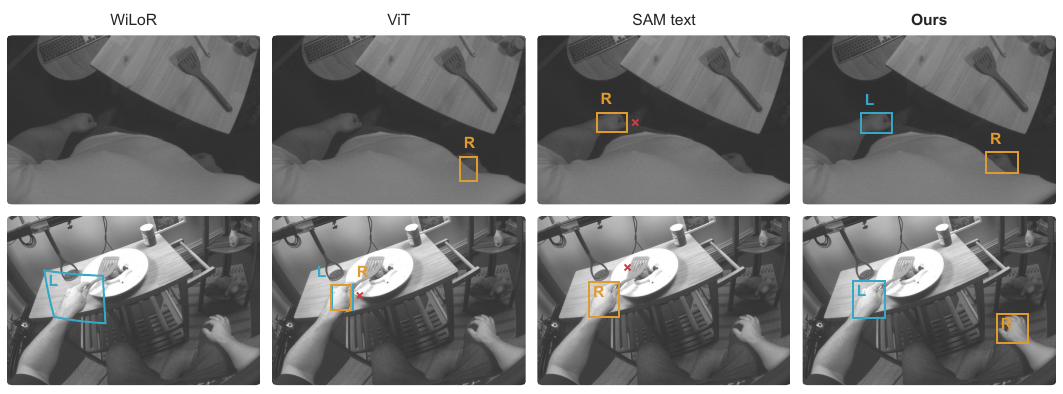}
    \caption{\textbf{Target-hand association on HOT3D~\cite{hot3d}.} Two independent clips illustrate missed detections and left--right confusion. Cyan/amber denote left/right predictions; red crosses mark side errors. All methods share the same crop within each row.}
    \label{fig:hand-side-association}
\end{figure}
\input{tables/identity}

We compare ViTDet-H/ViTPose++-H rules~\cite{vitdet,vitpose}, SAM~3 left/right text prompts, and ViT-assisted association of SAM candidates to examine detection, side prompting, and candidate support. We evaluate GPT-6 Astra and Qwen before and after fine-tuning as inference-time wearer-hand selectors. All three configurations use EfficientTAM tracking and share the same metric reconstruction backend.

\noindent\textbf{Candidate support and association.}\enspace
Using SAM candidates in ViT-assisted association increases low-visibility recall by 11.20 percentage points over ViT rules, recovering more partially visible hands. Track-ID switches rise from 8.17 to 11.51 per 1,000 reference instances, showing that temporal assignment remains difficult with broader candidate support. SAM left/right text prompts also miss many reference targets. These comparisons motivate using wearer context for target selection. Figure~\ref{fig:hand-side-association} illustrates missed hands and side confusion in the baseline outputs.

\noindent\textbf{Task-specific semantic selection.}\enspace
Astra + TAM's strong identification and reconstruction results support context-aware selection. Comparing Qwen + TAM before and after fine-tuning isolates task-specific learning within the same pipeline. Fine-tuning raises overall identification recall to 98.55\% and low-visibility recall from 76.19\% to 93.09\%, the highest among the compared configurations. Precision, matched-side accuracy, and track-ID stability also improve. Reliable identification of partially visible hands helps extend motion annotation to unconstrained egocentric demonstrations, where objects can occlude the hands.

\noindent\textbf{Impact on reconstruction.}\enspace
With the reconstruction backend fixed, fine-tuning Qwen reduces absolute MPJPE by 19.5\% and raises complete-hand coverage by 14.59 percentage points (Table~\ref{tab:identity}(b)).

\input{sections/robot_policy_learning}

\subsection{Ablation Studies}

We compare four configurations to assess metric anchoring, hand structure, and backend refinement (\mbox{Table~\ref{tab:ablation}}). All configurations share the fine-tuned Qwen--EfficientTAM front end evaluated in Sec.~4.3. With this front end and a shared median hand shape, the monocular control retains HaWoR's monocular scale and placement, achieving 51.98\,mm absolute MPJPE compared with 79.53\,mm for standalone HaWoR. Full further reduces the error to 16.22\,mm.

\input{tables/ablation}

\noindent\textbf{Model and geometry.}\enspace
Adding stereo constraints reduces absolute MPJPE from 51.98 to 16.93\,mm (67.4\%), while PA-MPJPE remains nearly unchanged (6.81 versus 6.77\,mm). The gain before alignment and the similar errors after alignment support the role of stereo anchoring in correcting scale and placement while preserving HaWoR's articulated hand structure.

\begingroup\brokenpenalty=10000
Direct triangulation provides the lowest wrist translation error, yet its joint reconstruction is less accurate and less complete than Stereo + MANO. Combining stereo observations with the MANO structure reduces PA-MPJPE from 14.33 to 6.77\,mm and improves complete-hand coverage. This comparison shows the complementary value of the two sources: stereo observations anchor metric placement, while the model supplies articulated structure that triangulation alone does not reliably recover.
\par\endgroup

\noindent\textbf{Backend refinement.}\enspace
Once metric placement and hand structure are established, backend refinement primarily smooths the reconstructed motion. Full reduces joint jitter from 14.39 to 4.34\,mm/frame$^2$, alongside smaller improvements in absolute joint error and complete-hand coverage.

%% file: tables/main_results.tex
\begin{table}[!t]
\centering
\setlength{\tabcolsep}{0.6pt}
\caption{\textbf{Metric reconstruction and hand detection.} Rec. denotes detection recall. Errors are in mm and rates in \%. Bold and underlining mark the best and second-best results.}
\label{tab:main}
\small
\begin{tabular*}{\textwidth}{@{\extracolsep{\fill}}llcccc@{\hspace{5pt}}cccc@{\hspace{5pt}}cccc@{}}
\toprule
& & \multicolumn{4}{c}{HOT3D-Quest} & \multicolumn{4}{c}{UmeTrack} & \multicolumn{4}{c}{SHOW3D}\\
\cmidrule(lr){3-6}\cmidrule(lr){7-10}\cmidrule(lr){11-14}
Method & Input & Abs.$\downarrow$ & RTE$\downarrow$ & Rec.$\uparrow$ & PCK@50$\uparrow$ & Abs.$\downarrow$ & RTE$\downarrow$ & Rec.$\uparrow$ & PCK@50$\uparrow$ & Abs.$\downarrow$ & RTE$\downarrow$ & Rec.$\uparrow$ & PCK@50$\uparrow$\\
\midrule
HaMeR~\cite{hamer} & Image & 82.71 & 61.14 & 90.63 & 43.01 & 64.56 & 60.90 & 96.00 & 49.39 & 137.75 & 141.53 & 93.55 & 58.69\\
WiLoR~\cite{wilor} & Image & 73.79 & 52.95 & 74.13 & 39.26 & 56.52 & 53.61 & 85.12 & 46.38 & \underline{49.57} & \underline{51.42} & 85.48 & 61.63\\
EgoForce~\cite{egoforce} & Image & \underline{49.17} & \underline{49.80} & 85.68 & 63.27 & 61.04 & 60.68 & 81.26 & 55.28 & 58.45 & 59.46 & 84.35 & 56.03\\
HaWoR~\cite{hawor} & Video & 79.53 & 75.34 & 88.03 & 63.77 & 47.45 & 42.51 & 92.90 & 65.77 & 59.70 & 53.57 & 93.31 & 63.17\\
MINT~\cite{mint} & Video & 86.51 & 83.28 & 86.48 & 27.36 & 52.32 & 44.85 & 93.52 & 55.28 & 86.12 & 79.07 & 90.61 & 22.41\\
ACE-Ego-Hand~\cite{acehand} & Video & 168.82 & 177.02 & \textbf{96.67} & 2.07 & 153.24 & 144.92 & 89.61 & 0.83 & 95.78 & 107.45 & \textbf{97.46} & 18.17\\
\midrule
UmeTrack~\cite{umetrack} & Stereo & 57.84 & 51.72 & 92.00 & \underline{78.34} & \underline{32.25} & \textbf{31.99} & \underline{97.53} & \textbf{91.39} & 118.17 & 108.52 & 91.84 & \underline{65.37}\\
POEM-v2~\cite{poemv2} & Stereo & 162.52 & 160.70 & 86.21 & 42.38 & 84.11 & 80.71 & 92.47 & 51.53 & 269.08 & 272.09 & 86.91 & 61.92\\
OmniHands~\cite{omnihands} & Stereo & 135.87 & 118.25 & 91.77 & 29.97 & 93.40 & 82.46 & \textbf{97.65} & 37.62 & 154.29 & 151.14 & 92.03 & 40.70\\
\midrule
STIER & Stereo & \textbf{16.22} & \textbf{17.71} & \underline{96.37} & \textbf{93.57} & \textbf{28.77} & \underline{33.11} & 95.62 & \underline{85.64} & \textbf{22.97} & \textbf{27.66} & \underline{93.90} & \textbf{87.79}\\
\bottomrule
\end{tabular*}
\end{table}

%% file: tables/identity.tex
\begin{table}[!t]
\centering
\setlength{\tabcolsep}{0.7pt}
\captionsetup{justification=raggedright,singlelinecheck=false}
\caption{\textbf{Target-hand association on HOT3D~\cite{hot3d}.} FT indicates fine-tuning. Prec. and Rec.\ denote precision and recall. Side: matched-side accuracy; IDSw: switches per 1,000 reference instances; Low vis.: nonzero visibility $\leq50\%$. \mbox{Rates in \% and Abs.\ in mm.} \mbox{Best in bold; second best underlined.}}
\label{tab:identity}
\begin{tabular*}{\linewidth}{@{}l@{\hspace{0.55em}}l@{\hspace{1.15em}\extracolsep{\fill}}*{9}{c}@{}}
\toprule
\multicolumn{2}{@{}l}{}
& \multicolumn{6}{c}{\textbf{(a) Target-hand association}}
& \multicolumn{3}{c}{\textbf{(b) 3D reconstruction}}\\
\cmidrule(lr){3-8}\cmidrule(lr){9-11}
\multicolumn{2}{@{}l}{\textbf{Configuration}}
& \multicolumn{3}{c}{Identification} & \multicolumn{2}{c}{Identity}
& Low vis. & & &\\
\cmidrule(lr){3-5}\cmidrule(lr){6-7}\cmidrule(lr){8-8}
& & Prec.$\uparrow$ & Rec.$\uparrow$ & F1$\uparrow$
& Side$\uparrow$ & IDSw$\downarrow$
& Rec.$\uparrow$ & Abs.$\downarrow$ & PCK@50$\uparrow$ & Cov.$\uparrow$\\
\midrule
A & ViT rules & \underline{97.61} & 86.69 & 91.67 & \underline{99.22} & 8.17 & 65.36& 23.13 & 82.12 & 86.26\\
B & SAM text & 95.63 & 70.41 & 78.49 & 96.79 & \textbf{0.07} & 61.20& 28.48 & 64.45 & 66.43\\
C & SAM + ViT & 97.05 & 90.35 & 93.49 & 98.25 & 11.51 & 76.56& 18.06 & 82.29 & 84.71\\
D & Astra + TAM & 96.73 & \underline{97.32} & \underline{96.95} & 98.38 & 4.52 & \underline{89.48}& \textbf{14.92} & \underline{92.33} & \underline{94.19}\\
\midrule
E & Qwen (w/o FT) & 95.68 & 88.91 & 91.98 & 96.65 & 8.01 & 76.19& 18.86 & 79.75 & 82.04\\
F & Qwen (FT) & \textbf{97.84} & \textbf{98.55} & \textbf{98.12} & \textbf{99.63} & \underline{4.45} & \textbf{93.09}& \underline{15.18} & \textbf{94.84} & \textbf{96.63}\\
\bottomrule
\end{tabular*}
\end{table}

%% file: sections/robot_policy_learning.tex
\subsection{Real-Robot Policy Learning}
\label{sec:robot}

We compare WiLoR, MINT, and STIER as sources of motion supervision using the same 100 human demonstrations per task. A flow-matching policy based on HumanEgo~\cite{humanego} uses the hand poses recovered by each method and shares the grasp labels derived from STIER across all three conditions. The hand-to-robot mapping, policy architecture, and training protocol are identical across conditions.

\input{sections/robot_task_figure}
\input{tables/robot_results}

The three tasks are \textit{Pick \& Place} (placing an object into a tray), \textit{Stack} (stacking two cups), and \textit{Wipe} (wiping a tabletop with a cloth). All policies are evaluated under matched initial conditions (Fig.~\ref{fig:robot-tasks}). The supplementary material details the action representation, deployment mapping, and policy training settings.

\noindent\textbf{Policy performance.}\enspace
STIER-derived supervision yields the highest success rate on all three tasks (Table~\ref{tab:robot}), averaging 60.0\% versus 22.5\% averaged over the two monocular supervision baselines. On Stack, STIER succeeds in 7 of 20 trials, whereas neither baseline completes the task. The success gains demonstrate the value of STIER's motion annotations for policy training.
\par

%% file: sections/robot_task_figure.tex
\begin{figure}[!t]
    \centering
    \includegraphics[width=0.80\linewidth]{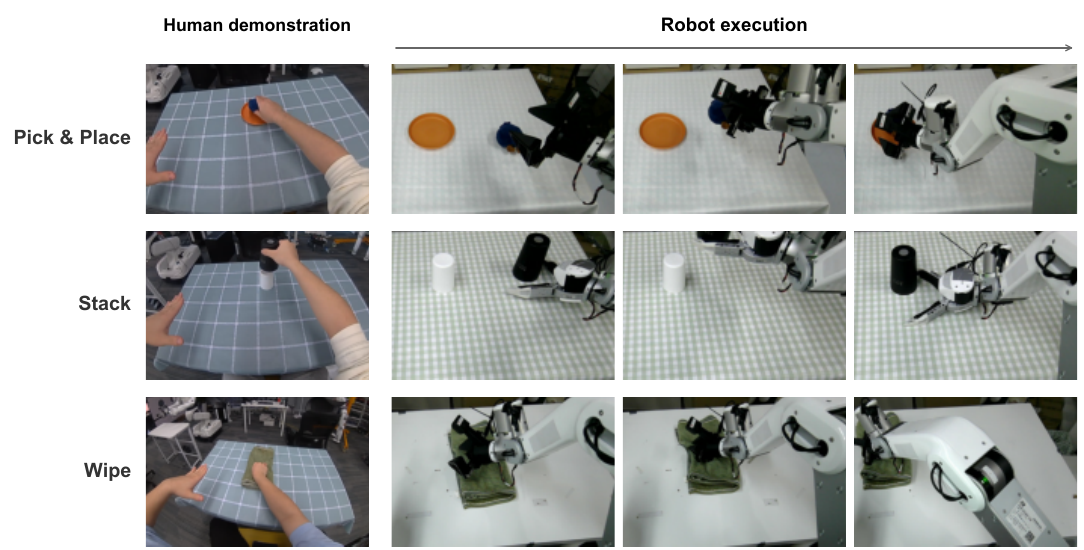}
    \caption{\textbf{Real-robot tasks.} Human demonstrations (left) and STIER-trained policy rollouts (right).}
    \label{fig:robot-tasks}
\end{figure}

%% file: tables/robot_results.tex
\begin{table}[!t]
\centering
\caption{\textbf{Policy success rates (\%) by motion-supervision source.} 20 trials per method and task; mean over three tasks. Bold/underline: best/\mbox{second best}.}
\label{tab:robot}
\setlength{\tabcolsep}{3pt}
\begin{tabular*}{0.75\linewidth}{@{\extracolsep{\fill}}lcccc@{}}
\toprule
Hand-motion source & Pick \& Place & Stack & Wipe & Mean\\
\midrule
WiLoR & \underline{15} & \underline{0} & \underline{70} & \underline{28.3}\\[2pt]
MINT & 10 & \underline{0} & 40 & 16.7\\[2pt]
\textbf{STIER (ours)} & \textbf{45} & \textbf{35} & \textbf{100} & \textbf{60.0}\\[2pt]
\bottomrule
\end{tabular*}
\end{table}

%% file: tables/ablation.tex
\begin{table}[!t]
\centering
\setlength{\tabcolsep}{5pt}
\caption{\textbf{Reconstruction ablation on HOT3D~\cite{hot3d}.} Errors are in mm, rates in \%, and jitter in mm/frame$^2$. Bold and underlining indicate the best and second-best results.}
\label{tab:ablation}
\begin{tabularx}{0.86\linewidth}{@{}>{\raggedright\arraybackslash}Xcccccc@{}}
\toprule
Configuration & Abs.$\downarrow$ & PCK@50$\uparrow$ & Cov.$\uparrow$ & RTE$\downarrow$ & PA$\downarrow$ & Jitter$\downarrow$\\
\midrule
Monocular model & 51.98 & 59.18 & \textbf{97.22} & 49.36 & 6.81 & 17.03\\
Direct triangulation & 23.80 & 84.50 & 87.60 & \textbf{15.17} & 14.33 & 27.11\\
Stereo + MANO & \underline{16.93} & \underline{91.68} & 94.45 & 18.45 & \textbf{6.77} & \underline{14.39}\\
\midrule
\textbf{Full} & \textbf{16.22} & \textbf{93.57} & \underline{96.08} & \underline{17.71} & \underline{6.78} & \textbf{4.34}\\
\bottomrule
\end{tabularx}
\end{table}

%% file: sections/05_conclusion.tex
\section{Conclusion}
We presented STIER, an offline framework for metric hand-motion reconstruction from calibrated stereo egocentric videos. A task-fine-tuned VLM and temporal tracking establish wearer-hand observations, while calibrated geometry anchors the scale and position of pretrained temporal hand estimates.

Experiments on HOT3D, UmeTrack, and SHOW3D demonstrate improved absolute joint accuracy across capture configurations. Controlled comparisons link task-specific selection to reconstruction gains and show how stereo geometry complements temporal hand structure. Under shared policy-learning conditions, the recovered motion also improves success across three real-robot tasks.
\par

%% file: sections/supplement.tex
\providecommand{\mainpaperref}[2]{\ref{#1}}
\setcounter{figure}{0}
\renewcommand{\thefigure}{S\arabic{figure}}
\renewcommand{\theHfigure}{supp.\arabic{figure}}
\setcounter{table}{0}
\renewcommand{\thetable}{S\arabic{table}}
\renewcommand{\theHtable}{supp.\arabic{table}}

\section{Evaluation Protocol and Baselines}
\label{app:details}

\begin{table}[!ht]
\centering
\setlength{\tabcolsep}{3pt}
\caption{\textbf{Evaluation sets.}}
\label{tab:supp-datasets}
\begin{tabularx}{0.75\linewidth}{@{}>{\raggedright\arraybackslash}Xrrrr@{}}
\toprule
Dataset & Clips & Recordings & People & Frames\\
\midrule
HOT3D-Quest~\cite{hot3d} & 240 & 48 & 7 & 36,000\\
\quad Identity subset & 48 & 24 & 7 & 7,200\\
UmeTrack~\cite{umetrack} & --- & 198 & 9 & 84,844\\
SHOW3D~\cite{show3d} & --- & 64 & 8 & 65,353\\
\bottomrule
\end{tabularx}
\end{table}

\noindent\textbf{Matching.}\enspace
We expand reference boxes by 10\% and match overlapping predicted and reference boxes one-to-one. Detection recall (Table~\mainpaperref{tab:main}{1}) counts correct-side matches to boxes from projected reference meshes on frames with complete bilateral labels. For the identity study (Table~\mainpaperref{tab:identity}{2}(a)), we maximize spatial matches per view and break ties by summed IoU. Correct-side matches count toward precision and recall. Side accuracy is their share of all spatial matches. Frame accuracy (Fig.~\mainpaperref{fig:teaser}{1}(c)) is the share of frames with every reference hand matched on the correct side and no extra detections. An ID switch occurs when a reference hand's track ID changes between matches, even across a detection gap. In the identity subset (Table~\ref{tab:supp-datasets}), 1,657 of 27,955 labeled hand instances across views have low visibility ($0<\text{visibility}\leq50\%$).

\noindent\textbf{Reconstruction scoring.}\enspace
A reference hand enters 3D scoring if each view has a valid joint projected inside the image at positive depth. The 20 shared joints are the wrist, three thumb joints, and four per other finger. Position errors use valid prediction--reference joint pairs. For root-relative MPJPE (RR-MPJPE, Fig.~\mainpaperref{fig:teaser}{1}(c)), we center each prediction and reference at its own wrist. PCK@50 counts missing predictions as misses over all valid reference joints. Coverage is the fraction of complete reference hands with all 20 joints predicted. We pool HOT3D clips by source recording and weight recordings equally. Table~\mainpaperref{tab:identity}{2}(b) uses the 14,251 complete reference hands in the identity subset.

\noindent\textbf{Baseline inputs.}\enspace
Monocular baselines use the primary view. We convert HaMeR~\cite{hamer} and WiLoR~\cite{wilor} translations with calibrated intrinsics and rescale intrinsics for ACE-Ego-Hand~\cite{acehand} (K-given). EgoForce~\cite{egoforce} and MINT~\cite{mint} retain native preprocessing. HaWoR~\cite{hawor} uses its infiller and masked DROID-SLAM~\cite{droidslam} poses scaled by Metric3Dv2~\cite{metric3dv2}. With calibrated stereo, POEM-v2~\cite{poemv2} uses predicted crops and OmniHands~\cite{omnihands} uses per-hand PnP. For UmeTrack~\cite{umetrack} on its native dataset, we use the poses supplied with the data together with predicted crops and a generic skeleton.

\section{Qwen Wearer-Hand Selection}
\label{app:implementation}

\subsection{Selection task and training}
\label{app:selector-training}
\noindent\textbf{Joint selection.}\enspace
Qwen3.5-9B~\cite{qwen35model} receives the full frame with SAM~3~\cite{sam3} candidate IDs overlaid, followed by local crops in ID order. The full view helps identify the wearer, and the crops show wrist and forearm cues for anatomical side. In one response, the model assigns a candidate ID or \texttt{null} to each side, as in \verb|{"left":"H1","right":null}|. It selects one representative if proposals depict the same hand. Candidate IDs apply within a frame. EfficientTAM~\cite{efficienttam} propagates the selected masks across frames.

\noindent\textbf{Training data.}\enspace
We supplement EgoSuite100K~\cite{lightwheel2026egosuite} (3,555 frames from 39 recordings) with 1,184 frames from 26 self-collected egocentric recordings to provide more examples of selecting the wearer's hands from competing proposals. At least three candidates appear in 52\% of the self-collected frames versus 19\% of the EgoSuite100K frames. Across both sources, 4,020 frames have two reference selections, 327 have one, and 392 have none. The last two groups teach the model when to leave a side unassigned.

\noindent\textbf{Supervised fine-tuning.}\enspace
We group screened GPT-6 Astra ownership and side labels by frame to form paired ID targets. We exclude frames with unresolved candidate assignments or conflicting labels and split training and validation by recording group. We retain the original sampling proportions and weight EgoSuite100K and self-collected losses 70:30, upweighting the self-collected frames from their 25\% share. We train 21.6M LoRA~\cite{lora} parameters in the language-model linear layers (rank 8, $\alpha=16$, dropout 0.05). The base model, vision encoder, and projector stay frozen. We apply cross-entropy to the answer tokens and train for three epochs on one RTX 5090 with AdamW~\cite{adamw}, a learning rate of $2\times10^{-5}$, and 16 frames per update. Checkpoint selection uses held-out F1 weighted 80:20 between EgoSuite100K and the self-collected recordings. The checkpoint after epoch two achieves the \mbox{highest weighted F1 (97.89\%).}

\begin{table}[!t]
\centering
\renewcommand{\arraystretch}{1.17}
\setlength{\tabcolsep}{4pt}
\captionsetup{singlelinecheck=false}
\caption{\textbf{Wearer-hand selection.} (a) Precision (Prec.), recall (Rec.), and F1. (b) HOT3D match counts.}
\label{tab:supp-selector}
\begin{tabular*}{\linewidth}{@{\extracolsep{\fill}}l*{9}{r}@{}}
\toprule
\multicolumn{10}{@{}l}{\textit{(a) Selection quality (\%)}}\\
& \multicolumn{3}{c}{EgoSuite100K} & \multicolumn{3}{c}{Self-collected} & \multicolumn{3}{c}{HOT3D}\\
\cmidrule(lr){2-4}\cmidrule(lr){5-7}\cmidrule(l){8-10}
Selector
& Prec.$\uparrow$ & Rec.$\uparrow$ & F1$\uparrow$
& Prec.$\uparrow$ & Rec.$\uparrow$ & F1$\uparrow$
& Prec.$\uparrow$ & Rec.$\uparrow$ & F1$\uparrow$\\
\midrule
Qwen3.5-4B & \underline{97.14} & \underline{97.14} & \underline{97.14} & 53.01 & 69.84 & 60.27 & 86.27 & 87.52 & 86.89\\
Qwen3.5-9B & \textbf{100.00} & \textbf{100.00} & \textbf{100.00} & 67.65 & 36.51 & 47.42 & \underline{96.47} & 88.97 & 92.57\\
\midrule
GPT-6 Astra & \textbf{100.00} & \textbf{100.00} & \textbf{100.00} & \underline{93.85} & \textbf{96.83} & \underline{95.31} & 94.80 & \underline{95.66} & \underline{95.23}\\
GPT-6 Luna & \textbf{100.00} & \textbf{100.00} & \textbf{100.00} & 91.07 & 80.95 & 85.71 & 94.40 & 94.58 & 94.49\\
\midrule
Ours & \textbf{100.00} & \textbf{100.00} & \textbf{100.00} & \textbf{96.77} & \underline{95.24} & \textbf{96.00} & \textbf{97.12} & \textbf{97.47} & \textbf{97.29}\\
\bottomrule
\end{tabular*}
\par\smallskip
\begin{tabular*}{\linewidth}{@{\extracolsep{\fill}}lrrrr@{}}
\toprule
\multicolumn{5}{@{}l}{\textit{(b) HOT3D counts (553 reference hands)}}\\
& & & \multicolumn{2}{c}{Unmatched}\\
\cmidrule(l){4-5}
Selector & Correct$\uparrow$ & Wrong side$\downarrow$ & Ref.$\downarrow$ & Pred.$\downarrow$\\
\midrule
Qwen3.5-4B & 484 & 62 & \underline{7} & 15\\
Qwen3.5-9B & 492 & \underline{14} & 47 & \textbf{4}\\
\midrule
GPT-6 Astra & \underline{529} & 18 & \textbf{6} & \underline{11}\\
GPT-6 Luna & 523 & 20 & 10 & \underline{11}\\
\midrule
Ours & \textbf{539} & \textbf{5} & 9 & \underline{11}\\
\bottomrule
\end{tabular*}

\end{table}

\subsection{Comparison with untuned Qwen}
On the self-collected industrial recordings, Ours achieves 96.00\% F1 and 95.24\% recall, compared with 47.42\% F1 and 36.51\% recall for untuned Qwen3.5-9B (Table~\ref{tab:supp-selector}(a)). Precision is 96.77\% for Ours and \mbox{67.65\% for the untuned model.}

In the 265 sampled HOT3D images with two reference hands, the fine-tuned selector assigns both hands to the correct anatomical sides in 257 images (96.98\%), compared with 220 (83.02\%) for untuned Qwen3.5-9B. Across all sampled images, the selectors leave 9 and 47 of the 553 reference hands unmatched, respectively (Table~\ref{tab:supp-selector}(b)). In full-clip tracking, low-visibility recall rises from 76.19\% to 93.09\% after fine-tuning (Table~\mainpaperref{tab:identity}{2}(a)).
\par

\subsection{Selection quality}
\label{app:selector-quality}
\noindent\textbf{Evaluation images.}\enspace
Table~\ref{tab:supp-selector}(a) compares the five configurations on the same evaluation images. For HOT3D, we sample both views at three timestamps per clip (288 images) and use official annotations. GPT-6 Astra labeled the 140 EgoSuite100K and 60 self-collected images, and we reviewed the annotations and corrected side labels where needed. Their recordings are held out from training and checkpoint selection. We pool counts by dataset to compute precision, recall, and F1, counting matches only when the hand and anatomical side are correct.

\medskip

\noindent\textbf{HOT3D.}\enspace
The main difference on HOT3D is in side assignment (Table~\ref{tab:supp-selector}(b)). Our selector makes five wrong-side assignments, compared with 18 for Astra and 20 for Luna. Relative to Astra, it makes 13 fewer side errors and leaves three more reference hands unmatched, for a net gain of 10 correct matches. Its F1 reaches 97.29\%, 2.06 percentage points above Astra and 2.80 above Luna.
\par

\noindent\textbf{EgoSuite100K and self-collected recordings.}\enspace
On EgoSuite100K, Ours and three baselines correctly identify all 280 reference hands. Our self-collected industrial recordings include scenes with competing hand proposals (Sec.~\ref{app:selector-training}). Ours achieves 96.00\% F1 on these recordings. Astra follows closely at 95.31\% and leads in recall (96.83\%). Ours comes within 1.6 percentage points of Astra in recall and takes roughly one-seventieth as long in the selector timing test (Sec.~\ref{app:selector-cost}).
\par

\subsection{Inference efficiency}
\label{app:selector-cost}
\noindent\begin{minipage}[t]{0.46\linewidth}
\vspace{0pt}
\centering
\includegraphics[width=\linewidth]{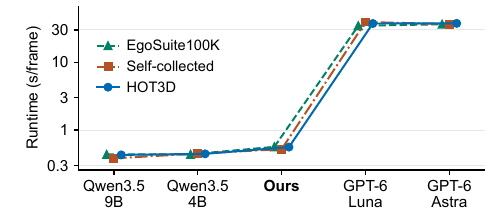}
\captionsetup{skip=5pt,justification=raggedright,singlelinecheck=false}
\captionof{figure}{\textbf{Mean single-frame selector runtime.} The vertical axis is logarithmic.}
\label{fig:selector-runtime}
\end{minipage}\hfill
\begin{minipage}[t]{0.52\linewidth}
\vspace{0pt}
\noindent\textbf{Single-frame runtime.}\enspace
Ours averages 0.52--0.57\,s per frame locally across the three datasets, compared with 0.38--0.45\,s for untuned Qwen (Fig.~\ref{fig:selector-runtime}). On the self-collected images, single-frame selection averages 0.52\,s for Ours and 36.50\,s for hosted Astra at high reasoning effort, a latency ratio of about 70. Local timings average three warmed runs on an RTX 5090, from input loading through output parsing. Hosted timings include CLI launch, the request round trip, and response parsing.
\end{minipage}\par

\section{Additional Reconstruction Results}
\label{app:additional-results}

\subsection{Articulated pose and temporal stability}
For the benchmark runs in Table~\mainpaperref{tab:main}{1}, we compute PA-MPJPE by fitting a similarity transform to each complete matched hand. In the system comparison (Table~\ref{tab:supp-reconstruction}), Ours ranks first on both PA-MPJPE and jitter on HOT3D-Quest and second on both metrics on UmeTrack and SHOW3D. On SHOW3D, Ours is within 0.20\,mm of WiLoR in PA-MPJPE and reduces jitter from 23.17 to 7.28\,mm/frame$^2$.

\begin{table}[!t]
\centering
\setlength{\tabcolsep}{6pt}
\renewcommand{\arraystretch}{1.09}
\caption{\textbf{Aligned pose error and motion jitter.} PA is Procrustes-aligned MPJPE (mm). Jitter averages the magnitude of joint-position second differences over valid consecutive 30\,Hz frame triples (mm/frame$^2$).}
\label{tab:supp-reconstruction}
\begin{tabular*}{\linewidth}{@{\extracolsep{\fill}}lrrrrrr@{}}
\toprule
& \multicolumn{2}{c}{HOT3D-Quest} & \multicolumn{2}{c}{UmeTrack} & \multicolumn{2}{c}{SHOW3D}\\
\cmidrule(lr){2-3}\cmidrule(lr){4-5}\cmidrule(l){6-7}
Method & PA$\downarrow$ & Jitter$\downarrow$ & PA$\downarrow$ & Jitter$\downarrow$ & PA$\downarrow$ & Jitter$\downarrow$\\
\midrule
HaMeR~\cite{hamer} & 8.74 & 30.65 & 11.80 & 26.24 & 10.60 & 121.31\\
WiLoR~\cite{wilor} & 8.28 & 19.25 & 11.15 & 15.27 & \textbf{9.77} & 23.17\\
EgoForce~\cite{egoforce} & 7.72 & 22.25 & 13.98 & 35.94 & 11.64 & 42.08\\
HaWoR~\cite{hawor} & \underline{7.45} & 15.38 & 11.63 & 13.12 & 10.11 & 18.83\\
MINT~\cite{mint} & 8.45 & 13.05 & 14.15 & 12.08 & 12.18 & 14.12\\
ACE-Ego-Hand~\cite{acehand} & 8.44 & \underline{4.48} & 13.16 & \textbf{3.83} & 11.14 & \textbf{4.89}\\
\midrule
UmeTrack~\cite{umetrack} & 10.40 & 17.13 & \textbf{7.16} & 20.51 & 11.70 & 89.95\\
POEM-v2~\cite{poemv2} & 16.70 & 288.81 & 20.07 & 75.64 & 16.86 & 561.71\\
OmniHands~\cite{omnihands} & 10.98 & 85.25 & 13.50 & 80.40 & 12.49 & 138.50\\
\midrule
Ours & \textbf{6.78} & \textbf{4.34} & \underline{10.71} & \underline{3.94} & \underline{9.97} & \underline{7.28}\\
\bottomrule
\end{tabular*}
\end{table}

\subsection{Reconstruction on common support}
\label{app:geometry-shared-support}
We rescore the first three configurations in Table~\mainpaperref{tab:ablation}{4} on the same 62,681 HOT3D hand instances and weight the 48 recordings equally. Combining stereo observations with temporal hand estimates yields an absolute MPJPE of 16.22\,mm, compared with 22.95\,mm for direct triangulation and 48.84\,mm for the monocular model. The combined approach achieves the lowest absolute MPJPE \mbox{in every recording.} Across recordings, the median reduction in absolute MPJPE relative to direct triangulation is 7.0\,mm, with an interquartile range of 4.6--8.3\,mm.

\subsection{Recovery and motion refinement}
\noindent\textbf{Region recovery.}\enspace
\label{app:motion}
We interpolate hand regions across short detection gaps within a track and estimate poses from the recovered crops (Fig.~\ref{fig:supp_temporal}(b)).

\noindent\textbf{Motion refinement.}\enspace
We smooth wrist translations with UKF/RTS~\cite{ukf,rts}, weighting observations by stereo geometry or depth-fit residuals. We fill the remaining gaps in world coordinates and align the completed motion at the gap boundaries with nearby metric poses for the same hand within the same camera trajectory segment. We focus on hand-motion reconstruction and obtain camera poses from an existing SLAM pipeline. Across all three benchmarks, we use masked DROID-SLAM~\cite{droidslam} with Metric3Dv2~\cite{metric3dv2} scale correction. With synchronized stereo images and inertial measurements, stereo visual--inertial odometry would likely yield more stable and accurate camera trajectories than the monocular pipeline used here.

\begin{figure}[!t]
\centering
% Reflow the two existing vector plots side by side, with shared labels.
\includegraphics[width=0.43\linewidth,trim=14bp 170.4bp 0bp 8bp,clip]{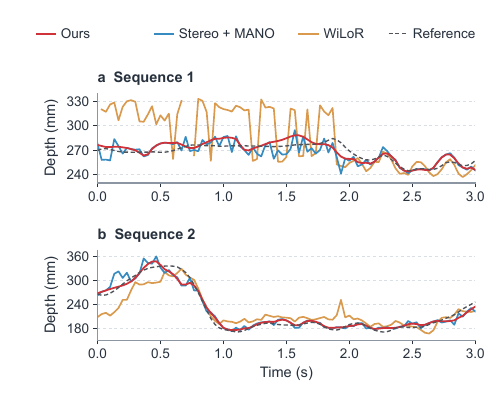}\par\smallskip
\includegraphics[width=0.47\linewidth,trim=18bp 94.4bp 0bp 30bp,clip]{figureS3.pdf}\hfill
\includegraphics[width=0.47\linewidth,trim=18bp 19.4bp 0bp 105.4bp,clip]{figureS3.pdf}\par
{\small Time (s)\par}
\caption{\textbf{Primary-camera wrist depth in two HOT3D~\cite{hot3d} sequences.} Dashed curves denote reference depth.}
\label{fig:temporal-response}
\end{figure}

\noindent Figure~\ref{fig:temporal-response} illustrates UKF/RTS smoothing before motion completion in two HOT3D sequences from the earlier Astra-based configuration. The smoothed trajectory retains the larger depth change in Sequence~2. On HOT3D-Quest, Full achieves a joint jitter of 4.34\,mm/frame$^2$, 69.8\% below Stereo + MANO (Table~\mainpaperref{tab:ablation}{4}) and 77.5\% below WiLoR (Table~\ref{tab:supp-reconstruction}). We use the refined STIER wrist poses to supervise the corresponding robot policies (Sec.~\ref{app:robot}).

\input{sections/robot_details}

\section{In-the-Wild Study}
\label{app:in-the-wild}

\smallskip

\begin{figure}[!t]
  \centering
  \captionsetup{singlelinecheck=false,justification=raggedright,skip=5pt}
  \includegraphics[width=0.75\linewidth,trim=0 3bp 0 8bp,clip]{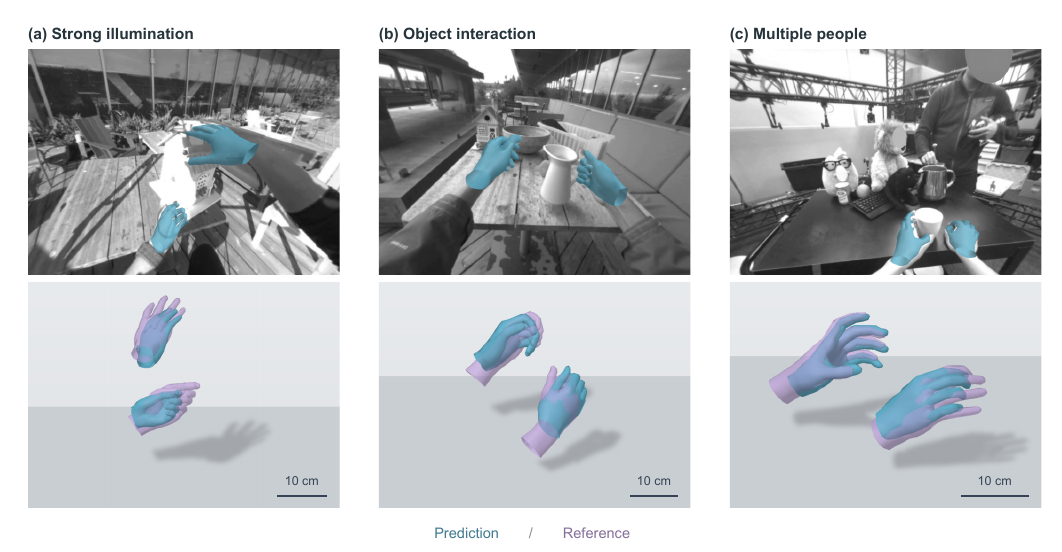}
  \caption{\textbf{Metric reconstruction on SHOW3D~\cite{show3d}.}
  Ours is shown in cyan and the reference in lilac.}
  \label{fig:supp_wild}
\end{figure}

\noindent\textbf{Metric placement in everyday scenes.}
In Figure~\ref{fig:supp_wild}(a), the reconstructed wrists align with the reference
in depth under strong sunlight. In (b), the metric view shows where the two hands
sit relative to each other as they handle a vessel. In the multi-person scene (c),
Ours follows the wearer's hands around the cup.
\par

\smallskip

\begin{figure}[!t]
  \centering
  \captionsetup{singlelinecheck=false,justification=raggedright,skip=5pt}
  \includegraphics[width=0.75\linewidth,trim=0 6bp 0 0,clip]{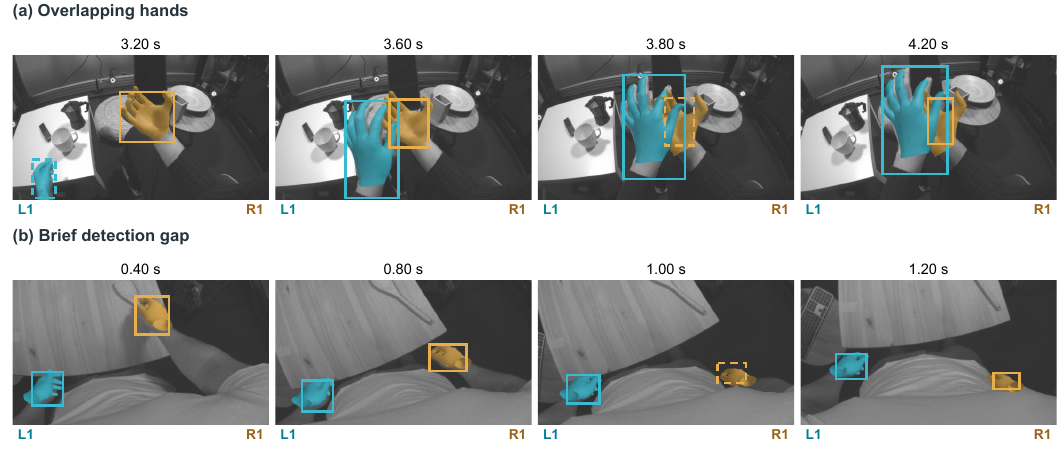}
  \caption{\textbf{Identity and region recovery on HOT3D~\cite{hot3d}.}
  (a) Overlapping hands. (b) Brief detection gap.}
  \label{fig:supp_temporal}
\end{figure}

\noindent\textbf{Identity through overlap and brief gaps.}
The left and right hands retain track IDs L1 and R1 as their image positions
cross in Fig.~\ref{fig:supp_temporal}(a). In Fig.~\ref{fig:supp_temporal}(b),
the dashed box marks the R1 crop recovered at 1.00\,s. We interpolate the crop
from the detections at 0.80 and 1.20\,s, then estimate the pose using the
original track ID.
\par

\input{sections/supplement_limitations}

%% file: sections/robot_details.tex
\section{Real-Robot Policy Learning Details}
\label{app:robot}

\begin{figure}[!t]
\centering
\begin{minipage}[t]{0.31\textwidth}
\vspace{0pt}
\textbf{(a) Head-camera view}\\[3pt]
\includegraphics[width=\linewidth,height=69pt,keepaspectratio]{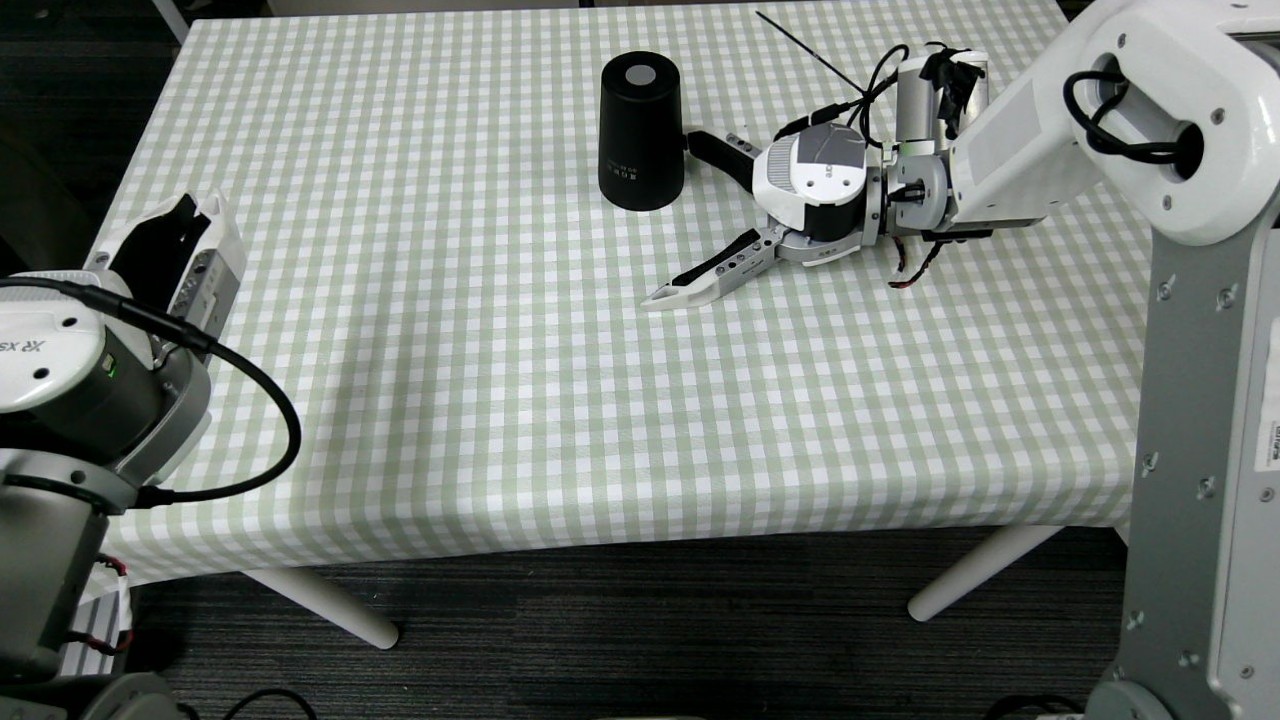}
\end{minipage}\hfill
\begin{minipage}[t]{0.65\textwidth}
\vspace{0pt}
\setlength{\fboxsep}{2pt}
\textbf{(b) Training and deployment}\\[4pt]
\textit{Training}\\[1pt]
\colorbox{paperaccent!9}{\parbox[c][24pt][c]{0.26\linewidth}{\centering Recovered\\hand poses}}
\hfill$\to$\hfill
\colorbox{paperaccent!9}{\parbox[c][24pt][c]{0.26\linewidth}{\centering Anchor-frame\\action targets}}
\hfill$\to$\hfill
\colorbox{paperaccent!9}{\parbox[c][24pt][c]{0.26\linewidth}{\centering Flow-matching\\policy}}\\[4pt]
\textit{Deployment}\\[1pt]
\colorbox{paperaccent!9}{\parbox[c][24pt][c]{0.26\linewidth}{\centering Head RGB and\\arm state}}
\hfill$\to$\hfill
\colorbox{paperaccent!9}{\parbox[c][24pt][c]{0.26\linewidth}{\centering Predict 50\\anchor-frame poses}}
\hfill$\to$\hfill
\colorbox{paperaccent!9}{\parbox[c][24pt][c]{0.26\linewidth}{\centering Execute 25\\at 30\,Hz}}
\end{minipage}
\captionsetup{skip=4pt}
\caption{\textbf{Real-robot setup and policy rollout.} (a) The X1 Pro
uses its right arm during \textit{Stack}. (b) Hand poses and shared grasp labels
supervise the policy, whose predicted poses map to tool center point (TCP) commands.}
\label{fig:supp-robot-deployment}
\par\medskip
\begingroup
\setlength{\tabcolsep}{8pt}
\renewcommand{\arraystretch}{1.06}
\captionsetup{singlelinecheck=false,justification=raggedright,skip=4pt}
\captionof{table}{\textbf{Real-robot task success criteria.}}
\label{tab:supp-robot-tasks}
\begin{tabularx}{\linewidth}{@{}l >{\raggedright\arraybackslash}X@{}}
\toprule
Task & Success criterion\\
\midrule
Pick \& Place & The object is fully inside the tray and remains still for 3\,s.\\
Stack & Once released, the black cup stays upright on the rim of the white cup for 3\,s.\\
Wipe & The gripper grasps the cloth and wipes the tabletop in one direction for the target distance.\\
\bottomrule
\end{tabularx}
\endgroup
\end{figure}

\subsection{Platform and action mapping}
\label{app:robot-action}
We use the head RGB camera and right 6-DoF arm of a Quanta X1 Pro (X Square
Robot). At startup we read the camera intrinsics and camera-to-base extrinsics.
The arm state comprises the measured TCP pose and gripper command. STIER
supplies 21 MANO~\cite{mano} joints and a wrist pose in the primary-camera frame.

\noindent\textbf{Pose and image alignment.}\enspace
In camera coordinates, $\mathbf u$ is the unit base up direction and
$\mathbf f$ is the unit horizontal projection of the optical axis. With
$\mathbf r=\mathbf f\times\mathbf u$, we form the camera-to-level rotation
$R_{\mathrm{level}}$. For a pose $T$ and the initial object pose
$T_{\mathrm{anchor}}$ in the level frame, the~relative~pose~is~$T^{\mathrm{ref}}$.
\[
\begin{aligned}
R_{\mathrm{level}}&=[\mathbf r,\mathbf f,\mathbf u]^\top,\\
T^{\mathrm{ref}}&=T_{\mathrm{anchor}}^{-1}T.
\end{aligned}
\]
We match the demonstration pitch with $H=K_vR_{\mathrm{pitch}}K^{-1}$,
where $H$ warps the image and $R_{\mathrm{pitch}}$ rotates the metric poses.
The physical and virtual cameras share an optical center at deployment
and have intrinsics $K$ and $K_v$, respectively.

\noindent\textbf{Policy inputs and execution.}\enspace
The policy receives a $240\times320$ image, a normalized anchor-center
projection for region attention, and hand--object tokens encoding entity type,
entity and hand positions and 6D rotations, and a state flag. At each
replanning step, the inverse hand-to-TCP transform maps the measured TCP pose
to a hand-pose input. We use 20 Euler integration steps to predict 50 poses
in the anchor frame (Fig.~\ref{fig:supp-robot-deployment}(b)). We map these poses
through $T_{\mathrm{anchor}}$ and the fixed hand-to-TCP transform, execute the
first 25 commands open-loop at 30\,Hz, then update observations and replan.
Before servo interpolation, we blend halfway from the previous command,
linearly for position and~spherically~for~rotation.

\subsection{Policy training and supervision}
\label{app:robot-training}
\noindent\textbf{Demonstrations and targets.}\enspace
WiLoR, MINT, and STIER supply wrist trajectories and hand orientations for
their respective policies. All policies share images, calibration, camera
poses, timestamps, object references, training-set normalization, and grasp
labels based on task-specific STIER fingertip-aperture thresholds. Each task
uses 100 demonstrations, including 20 at standard fixed positions and 80
collected for generalization. We split the demonstrations by recording.

\noindent\textbf{Policy and optimization.}\enspace
Following HumanEgo~\cite{humanego}, we condition a flow-matching policy on images
and hand--object tokens (Sec.~\ref{app:robot-action}). The policy uses six decoder
layers, width 384, eight heads, and visual patch size 16. We train from scratch
for 400 epochs with AdamW~\cite{adamw} ($10^{-4}$, batch size 32), weight decay 0.01, 200 warm-up steps, gradient clipping at 1.0, and
a weight EMA of 0.999. The loss weights for flow matching, position, rotation,
and grasp are $1{:}5{:}1{:}10$. Augmentations include color, resize-crop, cutout,
and target jitter.

\noindent\textbf{Pre-deployment checks.}\enspace
We decode predictions to metric poses and measure position error, rotation error,
and grasp-state agreement at 1, 5, 10, and 50 steps. HARD-3~\cite{humanarchivehard3}
reports different real-robot outcomes for configurations with similar offline
wrist errors.

\subsection{Trial protocol and success criteria}
\label{app:robot-task}
\label{app:robot-start}
Per task, all three policies share a nominal start pose, set by the
componentwise median position and SVD-based chordal mean rotation of the
initial hand poses in the level frame. Before each trial, we return objects
by hand to the task workspace, reset the gripper, interpolate to the start
pose in Cartesian space, and log the residual. We run 20 trials per method
and task, grouped by method. Table~\mainpaperref{tab:robot}{3} reports success
for the tasks in Figure~\mainpaperref{fig:robot-tasks}{5} \mbox{using the criteria in Table~\ref{tab:supp-robot-tasks}.}

%% file: sections/supplement_limitations.tex
\section{Limitations}
\label{app:limitations}
\noindent\begin{minipage}[t]{0.39\linewidth}
  \vspace{0pt}
  \centering
  \includegraphics[width=\linewidth,trim=0 5bp 0 0,clip]{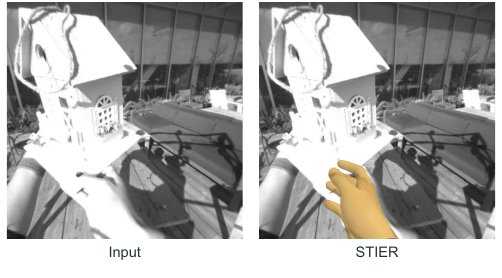}
  \captionsetup{skip=5pt,justification=raggedright,singlelinecheck=false}
  \captionof{figure}{\textbf{Object occlusion on SHOW3D~\cite{show3d}.}
  \mbox{Input (left), Ours (right).}}
  \label{fig:supp_failure}
\end{minipage}\hfill
\begin{minipage}[t]{0.59\linewidth}
\vspace{0pt}
During object manipulation, prolonged occlusion can leave too little visual
evidence to recover parts of the hand trajectory. In the SHOW3D example in
Figure~\ref{fig:supp_failure}, an object hides the wearer's left hand, which
is missing from the reconstruction. Future work will focus on improving
recovery under occlusion and reducing the time needed to annotate large video collections.
\end{minipage}\par